\documentclass[letterpaper]{article}
\usepackage{preprint}
\usepackage[hyphens]{url}
\usepackage{graphicx}
\usepackage{natbib}
\usepackage{caption}
\usepackage{algorithm}
\usepackage{algorithmic}

\usepackage{newfloat}
\usepackage{listings}
\DeclareCaptionStyle{ruled}{labelfont=normalfont,labelsep=colon,strut=off}
\floatstyle{ruled}
\newfloat{listing}{tb}{lst}{}
\floatname{listing}{Listing}

\usepackage{booktabs}
\usepackage[colorlinks=true,linkcolor=blue,citecolor=blue,urlcolor=blue]{hyperref}

\copyrighttext{Accepted at AAAI-27; extended version with appendix.}

\title{Once Generated, Many Times Served: Characterizing and Exploiting Content Recycling in Deep Research Agent Inference}
\author{
    Yilin Yang,
    Weidong Shi,
    Chengming Zhang\corresponding
}
\affiliations{
    University of Houston\\
    czhang59@central.uh.edu
}

\begin{document}

\maketitle

\begin{abstract}
Deep research agents are multi-agent systems that search, read, and write long,
citation-grounded reports. One task becomes hundreds of LLM calls, and the
bottleneck is inference, not retrieval: the calls take about 78\% of end-to-end
wall-clock under live web search, a share that depends on the accelerator. We
characterize this workload at the LLM-call layer (800 tasks, 15{,}296 calls)
around one property, \textbf{content recycling}: a span of text is generated
once but served many times. It is re-read during prefill, and re-emitted, often
verbatim, during decode. Recycling is uneven---per-call copy rates split into a
transcriptive and a transformative mode---yet it is \emph{predictable}. Our
central finding is that a call's copy rate can be read off the target model's
prompt-final hidden state by a linear probe, before the call decodes its first
token. We put that read-out to work at both ends of inference.
Attention-guided selective recomputation repairs only the reused tokens that
are both perturbed and attended to, and copy-rate-routed speculative decoding
picks each call's drafter in advance. Together they cut end-to-end latency by
17.0--23.8\% over the strongest prior stack in each serving regime, and by
33.7--45.0\% over vanilla vLLM (up to $1.82\times$), with report quality
statistically equivalent within a pre-registered margin.
\end{abstract}

\section{Introduction}
\begin{figure*}[t]
    \centering
    \includegraphics[width=\textwidth]{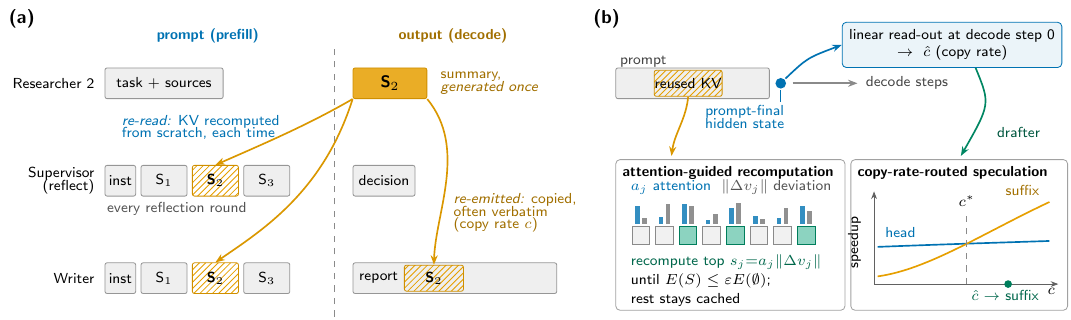}
    \caption{\textbf{Content recycling, and the serving layer that exploits
    it.} (a) A summary $S_2$ is \emph{generated once}, then \emph{served many
    times}. The supervisor re-reads it on every reflection round and the
    writer re-reads it at the end, so its KV is recomputed from scratch each
    time; the report then re-emits it, often verbatim (copy rate $c$). (b)
    One read of the prompt-final hidden state, before the first token is
    decoded, settles which drafter to speculate with ($\hat c$ against the
    crossing $c^{*}$); reused KV is repaired within a role-preset error
    budget $\varepsilon$ (recompute only tokens that both deviate and are
    attended to).}
    \label{fig:overview}
\end{figure*}

Deep research agents turn a question into an investigation: a supervisor
decomposes it and dispatches sub-tasks to researchers; each searches the web,
reads sources, and writes a \emph{summary}; the supervisor reflects on the
summaries and may launch further rounds; a writer finally reads them all to
produce a long, citation-grounded \emph{report}. Every role issues LLM calls,
and the bottleneck is inference, not retrieval: on the workload we study the
calls take about 78\% of end-to-end wall-clock under live web search. Over a trace of 800 tasks
and 15{,}296 generation calls, we characterize this workload at the LLM-call
layer and find a defining property: \textbf{content recycling}. A span of text
is generated once, yet the pipeline serves it many times, on both sides of
inference (Figure~\ref{fig:overview}). During prefill, the same content is
re-read by later calls, so its KV cache is recomputed from scratch again and
again. A prefix cache does not help: it fires only when a new prompt starts with
exactly the same tokens, whereas a summary arrives at a different position and
beside different neighbours in every prompt that reads it, so the cached KV no
longer matches. During decode, the same content is re-emitted, copied often
verbatim into later outputs. To our knowledge this is the first characterization of deep research
inference at the LLM-call layer with the text intact; prior agent traces
discard it~\cite{tracelab}. \emph{Once generated,
many times served.}

This recycling is not an implementation defect to be engineered away. It is the
price of using natural language as the interface between agents while requiring
fidelity: a supervisor cannot route on a lossy digest (truncating its context
to a quarter flips 23\% of its recorded decisions), and a writer cannot cite
what it has not been shown. The text will be re-served; the only question is
whether it is re-served expensively.

Harvesting it is hard because the workload is heterogeneous while existing
techniques are uniform. On the prefill side, cross-request KV reuse blends a
cached KV into the new prompt~\cite{cacheblend,kvcomm,droidspeak}, but the blend
is approximate, and methods that pick which tokens to recompute by KV deviation
alone~\cite{cacheblend} spend their budget on tokens no downstream query reads.
On the decode side, suffix-based speculation drafts from repeated
content~\cite{suffixdecoding} but runs the same way on every call, whereas copy
rates vary widely (8--91\%, bimodal). A fixed drafter wins on copy-heavy calls
and loses on rewrite-heavy ones. Adaptive methods act \emph{during} a
call---tuning draft length~\cite{specdecpp,banditspec} or learning a drafter
choice from observed acceptances~\cite{multidrafter-bandit}---so none of them
routes on a call's copy rate, the property that decides which drafter fits.

What makes such routing possible is our central finding: \textbf{a call's copy
rate is predictable before the call writes a single token}. A lightweight probe
on the target model's prompt-final hidden state forecasts, at decode step zero,
how much of its output the call will copy. Prompt-final hidden states are known
to encode global attributes of the upcoming generation---its length, its answer,
its confidence~\cite{dong2025}. We show that copy rate joins them: an
\emph{input-coupled} statistic---a property of the output's relation to the
prompt---not probed before, and predicted well enough to drive serving
decisions: a runtime adaptation problem becomes a prediction read off before
generation begins.

Guided by this structure we \textbf{measure} recycling and \textbf{exploit} it
at both ends of inference: \emph{attention-guided KV reuse} recomputes a reused
token only when its KV deviation is large \emph{and} the downstream query
attends to it, under a budget stated in error rather than in tokens;
copy-rate-routed speculation picks each call's drafter from two measured
speedup laws, training an EAGLE-3 head on the agent's own trajectories for the
rewrite-heavy calls where off-the-shelf heads fail. A third mechanism,
Plan--Fanout--Patch, restructures the writer so that the workload manufactures
recycling; because it alters what the writer emits, we price it separately from
the inference core.

This paper makes one central contribution and one supporting one:
\begin{itemize}
\item \textbf{One finding: copy rate is an input-coupled signal readable before
generation.} We characterize deep research inference at the LLM-call layer---we will
release the trace of 800 tasks and 15{,}296 calls---and show that a call's copy
rate is linearly decodable from the target's prompt-final hidden state at decode
step zero---accurately enough to drive serving decisions, and not a re-derivation
of the instruction template.
\item \textbf{A serving layer that cashes the finding in.} One read-out settles
the drafter, decided \emph{before the call decodes} rather than watched for
during it; whether a call's reused KV is repaired, and how much residual error
to tolerate, are preset by role. On mainstream deep research benchmarks the resulting
core cuts end-to-end latency by 17.0--23.8\% over the strongest prior stack in
each serving regime, and by 33.7--45.0\% over vanilla vLLM (up to $1.82\times$),
\emph{with report quality statistically equivalent within a pre-registered
margin}.
\end{itemize}

\section{Related Work}
\label{sec:related-work}

\paragraph{KV cache reuse.}
Prefix caching reuses the KV of an identical prompt prefix~\citep{radixattention},
and Prompt Cache extends reuse to modules at shifted
positions~\citep{promptcache}. A writer reads its summaries in arbitrary order and
subsets, so a shared prefix rarely exists; agent-aware systems work around this by
fixing the prefix order~\citep{plato}. Position-independent reuse lifts the
restriction, blending cached KV into a new prompt and recomputing part of it:
CacheBlend picks those tokens by KV deviation~\citep{cacheblend}, KVCOMM aligns
caches across agents~\citep{kvcomm}, DroidSpeak shares them across
models~\citep{droidspeak}, and RelayCaching forwards decode-produced KV to
downstream prefill~\citep{relaycaching}. Other lines select by query attention
alone, whether for recomputation~\citep{prophetkv,infoflowkv,qcfuse} or for
eviction~\citep{h2o,snapkv}. Every family reads one signal, deviation or
attention. We show the two are weakly correlated here ($r=0.21$) and recompute by
their \emph{product}, under a budget stated in error rather than in tokens.
Appendix~\ref{app:positioning} places each line's deciding signal in time: on the prefill side ours
is \emph{not} earlier than CacheBlend's---KV deviation is also computed inside
the prefill, so there the delta is what the signal is---while the timing delta
lives on the decode side, where one pre-call prediction settles the drafter.

\paragraph{Speculative decoding.}
Retrieval-based drafters propose tokens copied from the
context~\citep{llma,suffixdecoding,ngramtrie,samdecoding}; trained draft heads predict them from the
target's hidden state~\citep{eagle1,eagle3}, strengthened by candidate-tree
pruning~\citep{edd} or by training toward the target's own
distribution~\citep{distillspec,osd,aurora}, and agent deployments so far use
heads as-is~\citep{paypal-eagle}. Adaptive control exists, but it acts within a
call: SpecDec++ tunes draft length~\citep{specdecpp}, BanditSpec selects
hyper-parameters online~\citep{banditspec}, and multi-drafter selection has been
cast as a bandit over observed acceptances~\citep{multidrafter-bandit}. All of
these learn from acceptance observed during the call, so its first tokens are
spent discovering the regime. We route each call before it emits a token, with a
threshold read off the crossing of two measured speedup laws, and we specialize
the head on the agent's own trajectories.

\paragraph{Predicting a generation, and serving agents.}
Prompt-final hidden states are known to encode global attributes of the upcoming
response---its length, its reasoning steps, its answer, its
confidence~\citep{dong2025}; length prediction has scheduled
inference~\citep{zheng2023length}, single states decode into individual future
tokens~\citep{futurelens}, and probing lines read internal state for truthfulness
and latent knowledge~\citep{azaria2023,burns2023}. None of them probes an
\emph{input-coupled} attribute, a relation between the upcoming output and the
prompt, and where prediction has reached serving it decides \emph{when} requests
run, not \emph{how} a call executes. Systems-layer work schedules or restructures
agent calls---Parrot, Agentix, Skeleton-of-Thought, STORM,
Self-Refine~\citep{parrot,autellix,sot,storm,selfrefine}---and composes with what
we do below it. Workload studies of agents stop at the systems level and discard
message text~\citep{tracelab,agentic-workload-char,agent-memory}, or measure
overlap at other layers~\citep{agentic-search-wild,reporteval,byte-exact-dedup}.
Our copy metric descends from extractiveness measures in
summarization~\citep{grusky2018,copy-paste-rag}.

\section{Content Recycling in Deep Research}
\label{sec:characterization}

We instrument a production-shaped deep research pipeline, adapted from the
open-source \texttt{open\_deep\_research} framework~\cite{opendeepresearch} with
prompts and orchestration kept stock, and record every call's full input,
output and decode timing. The trace spans 800 tasks and
15{,}296 generation calls. LLM calls take 78\% of end-to-end wall-clock under
live web search, and 92\% under cached retrieval (retrieval 4\%, orchestration
4\%). That share is hardware-relative rather than a property of the workload---an
H100-class replay measures it at 64\% (Appendix~\ref{app:results}); what the characterization
establishes does not move with the accelerator, only the fraction a serving
layer can address does.

\paragraph{Recycling is the price of fidelity.}
Every summary re-enters the supervisor's prompt on each reflection round, and the
writer's prompt at the end. Repeated service is therefore fixed by the workflow,
and each of those calls prefills the summaries from scratch. The obvious response
is to compress what the agents show each other, and that is the expensive move. A
flipped supervisor decision either stops the investigation before the evidence is
in or pays for a round the agent did not need, so a low flip rate is not a small
effect. Distortion at
the \emph{representation} level already flips decisions. Blending that chooses what
to repair by KV deviation alone flips 8.1\% of supervisor decisions relative to
full recomputation at the repair budget we use throughout, and tasks containing a
flip score 2.6 RACE points lower. Distortion at the \emph{text} level is no cheaper:
replaying the trace's supervisor reflections with their context truncated to
75\%, 50\% and 25\% flips 6\%, 13\% and 23\% of the recorded decisions---a mild
trim already approaches the damage of blind blending, a hard trim nearly three
times worse. The writer's citation recall of 99.1 likewise depends on its sources being
present verbatim. What is cheap is restructuring that \emph{preserves} fidelity:
Plan--Fanout--Patch reorganizes the writer while still showing every section the
sources it must cite, for 0.2 RACE points. Our own criterion holds the flip rate
to 2.4\% at the same repair budget, and to 1.0\% once the budget is set by role,
but flips remain a risk we design against rather than remove. The text will be
served many times; the open question is whether it is served expensively.

\paragraph{Recycling on the decode side.}
The same content is also generated again. We quantify how much a call copies by
its \emph{copy rate} $c$: the fraction of its output that reproduces a contiguous
span of its input, measured as extractive coverage over spans of at least four
tokens~\cite{grusky2018}. Per-call copy rates span 8\% to 91\%, and every copied
token is decoded anew although it already exists in the input. Copying is pervasive but not monolithic: even in the most transcriptive calls
the longest verbatim span covers a median of only 41\% of the output, so
redundancy interleaves with connective rewriting---a fact that shapes which
mechanism can harvest it.

\begin{figure}[t]
    \centering
    \includegraphics[width=0.84\linewidth]{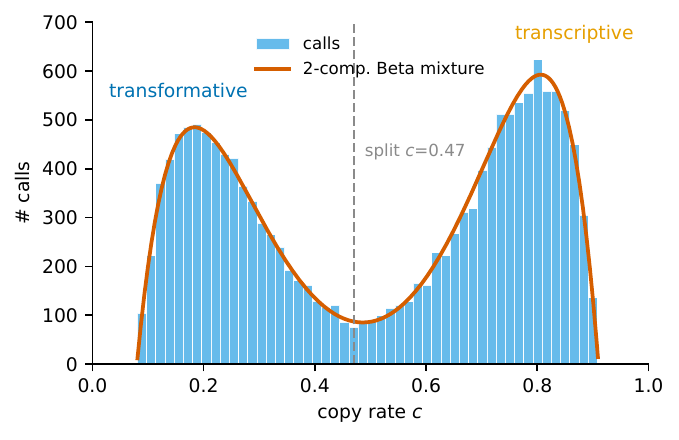}
    \caption{\textbf{Per-call copy rate is bimodal.} Distribution of $c$ across 15{,}296 calls with a two-component fit; the modes define the transcriptive and transformative call types.}
    \label{fig:copyrate}
\end{figure}

\paragraph{Copy rate is bimodal.}
The distribution of $c$ splits in two (Figure~\ref{fig:copyrate}): a
\emph{transcriptive} mode that reproduces its input nearly verbatim, and a
\emph{transformative} mode that rewrites and condenses. Hartigan's dip statistic
is $D=0.038$; at $n{=}15{,}296$ the accompanying $p$-value carries little
information, so we lean on the effect size and on a mixture comparison, where two
components beat one by $\Delta\mathrm{BIC}=412$. The split survives the controls
one would ask for---it is not an artifact of role (every role is bimodal on its
own, and majority-mode assignment by role misassigns 18\% of calls), of pooling
dependent calls, or of the minimum span length---and it reproduces on two further
targets and an independent framework (Appendix~\ref{app:charrobust}). Of nine deep research
frameworks and products we surveyed, seven re-ingest all prior summaries at a
coordinator step and eight pass all of them to a final writer, so the shape we
measure is the dominant one---though topologies outside this family, tool-loop
agents for instance, remain untested (Appendix~\ref{app:positioning}). The two modes want opposite
serving strategies, so a serving layer needs to know, per call, which one it is
about to see.

\subsection{Copy Rate Is Decodable Before Generation}
\label{sec:introspection}

Estimating $c$ per call looks doubly hopeless: fixing a strategy per role fails
because the same role spans both modes across tasks, and direct estimation looks
circular because $c$ is a property of an output that does not exist when the
serving decision must be made. Our central finding is that it need not be
measured after the fact, because \textbf{a call's copy rate is linearly decodable
from the target model's prompt-final hidden state before the call emits a single
token}. We attach a linear read-out to that layer-normalized state and train it
to predict $c$ at decode step zero. We write $\hat c$ for its prediction.

\textbf{The read-out has to name a bucket, not a number.} The probe explains 71\%
of the variance in $c$ ($R^2=0.71$, Spearman 0.83), and we do not claim it
recovers the true value: its mean absolute error is 0.12. What the serving layer
needs is the right side of the crossing point $c^{*}$ at which the two drafters
trade places, and it tolerates error in proportion to how much the choice
matters. The probe puts a call on the correct
side of $c^{*}$ on 89\% of calls (AUC 0.94, above 0.90 within every role). The
errors are also cheap where they occur: a misroute needs $\hat c$ and $c$ on
opposite sides of $c^{*}$, which happens on calls near $c^{*}$, where the two
drafters are almost equally fast. Coarsening the read-out makes the same point directly: routing on five 20-point
buckets of $\hat c$ keeps $1.69\times$ of the raw value's $1.70\times$, so a
prediction good to about ten points is worth as much as an exact one
(Appendix~\ref{app:probe}). The signal is also present immediately, since reading the state
after several generated tokens does not meaningfully improve it. And it is not a
re-derivation of surface cues: the probe beats a role-and-length baseline by 0.24
$R^2$, a frozen encoder over the whole prompt text reaches only 0.52, the Future
Lens route reaches 0.38 and routes at $1.38\times$, and the prediction moves in
the semantically expected direction under prompt perturbations (Appendix~\ref{app:probe}).

\textbf{The strongest control holds the instruction fixed.} Within
instruction-template buckets, where only the retrieved content varies, the probe
retains $R^2=0.41$, AUC 0.88 and a median Spearman of 0.52, while the prompt-only
encoder collapses to 0.18 and the surface baseline to 0.22. The drop from 0.71 is
the price of removing the template, and it is the honest measure of what the
hidden state adds over a designer's static prior. Its operational value is
measured directly in the ablations: a role$\times$template lookup, the strongest
such prior, routes at $1.35\times$ against the probe's $1.70\times$.

Copy rate is not an isolated curiosity: the same linear form
recovers further relations between the upcoming output and its input
(Appendix~\ref{app:probe}). Two further measurements guide the design. Among reused tokens, KV
deviation and downstream attention are only weakly correlated ($r=0.21$), so
being \emph{wrong} and being \emph{read} are distinct signals; and replaying the
trace shows that each drafter's per-call speedup is a predictable function of
$c$.

\section{System Design}
\label{sec:method}

Our system attacks recycling on both sides of a call. When a call re-reads content
an earlier call produced, we reuse that content's KV and recompute only the tokens
that matter. When a call generates, we speculate, choosing the drafter that fits
how much it copies. Both decisions read a signal available before the call writes
its first token.

\subsection{Attention-Guided Selective Recomputation}
\label{sec:kvreuse}

A downstream call---supervisor or writer---re-reads summaries that researchers
have generated. Recomputing their KV
repeats work the pipeline already did, so we load the cached KV instead. But that
KV was computed at different positions and in a different context, so blending it
in blindly shifts the downstream output. The design question is \emph{which} reused
tokens to recompute; prior work selects by KV \emph{deviation}, recomputing the
tokens whose cached value differs most from a fresh one~\cite{cacheblend}.

Consider one attention head at a downstream query position, attending over the
reused tokens. Its output is $o=\sum_j a_j v_j$ with $a_j=\mathrm{softmax}(q\cdot
k_j)$. Reuse replaces $v_j$ by $v_j+\Delta v_j$, so to first order, holding the
weights fixed, $\Delta o=\sum_j a_j \Delta v_j$. Recomputing a subset $S$ zeroes
those terms and leaves the first-order residual estimate $E(S)=\sum_{j\notin S}
a_j\|\Delta v_j\|$. This is a surrogate, not a bound: it holds the softmax weights
fixed while the reused keys also drift. We therefore validate it rather than claim
a guarantee. On held-out calls it tracks the true output error with Spearman 0.88,
degrading only to 0.83 on the most perturbed quartile (Appendix~\ref{app:overheads}), and the
realized relative error stays under the tolerance on 91\% of calls. The estimate is
separable, so at any budget it is minimized by taking the largest scores
$s_j=a_j\|\Delta v_j\|$. The criterion is a \emph{product}: a token must both
deviate \emph{and} be attended to. A badly wrong token that no downstream query
reads does not change the output, whereas deviation alone would spend budget on it.

\paragraph{A budget stated in error, not tokens.}
How \emph{many} tokens to recompute should not be a fixed quota, because calls
differ sharply in how perturbed their reused content is. We instead fix a
tolerance $\varepsilon$ on the relative residual: $S$ is the shortest
score-ranked prefix with $E(S)\le\varepsilon E(\emptyset)$. Here $E(\emptyset)$ is
the same estimate with nothing recomputed---the whole first-order error the call
would incur if we repaired nothing---so $\varepsilon$ says what fraction of that
error we are willing to leave behind, which needs no per-call scale. By
separability this prefix is the smallest set of tokens meeting the tolerance, so
each call spends the recomputation its own content requires
(Appendix~\ref{app:results}). For simplicity, the deployed system presets $\varepsilon$ by role,
tighter for roles whose perturbations can alter subsequent decisions
(Appendix~\ref{app:overheads}).

Figure~\ref{fig:overview}b sketches the procedure; Appendix~\ref{app:overheads} states it as
pseudo-code. We obtain both signals inside the prefill we already run. For
$\|\Delta v_j\|$ we recompute the reused tokens at a single gate layer, a choice
that is not delicate (Appendix~\ref{app:probe}), and compare against the cached value. For
$a_j$ we read the attention that the end-of-prompt query---the position about to
drive generation---places on the reused tokens at that same layer. This query
runs on still-approximate keys, so $a_j$ is a one-pass proxy. We accept it
because it needs no extra forward pass, its error is second order in the key
deviations we already treat as small, and the Appendix~\ref{app:overheads} controls show the
selection is robust: swapping in time-averaged decode attention changes the
selected set on only 7\% of tokens, and the ignored key drift contributes only
$0.04\,E(\emptyset)$ of output error.

\subsection{Copy-Rate-Routed Speculative Decoding}
\label{sec:decode}

On the decode side we speculate~\cite{leviathan2023,chen2023specsampling}: a cheap
drafter proposes next tokens, the target verifies them in one forward pass, and
accepted guesses do not change the output. The gain depends on the drafter fitting
the call. A \emph{suffix} drafter proposes tokens copied from the call's own
context~\cite{suffixdecoding}; it excels when the call copies and stalls when it
rewrites. A trained \emph{draft head} (EAGLE-3~\cite{eagle3}) predicts tokens from
the target's hidden state and covers the rewrite regime. Neither is best for both,
and the two regimes are common and sharply separated.

We route each call by the copy rate $\hat c$ that the probe reads before the
first token is decoded. Replaying the trace with each drafter and fitting
speedup against copy rate gives two curves: $S_{\mathrm{suffix}}(c)$ rises
steeply as accepted copy runs lengthen; $S_{\mathrm{head}}(c)$ is nearly flat. Their crossing $c^{*}$ is the
routing rule: calls with $\hat c > c^{*}$ go to the suffix drafter, the rest to
the head. Because copy rates are bimodal, most calls sit far from $c^{*}$, so
routing is robust to prediction error. The threshold is calibrated on the trace
rather than hand-tuned, and it must be re-calibrated per deployment because it
moves with the hardware and the serving stack: across our two targets it shifts
only slightly ($0.52$ vs.\ $0.55$), but hardware and load move it further, so a
new deployment should re-fit the two laws on its own trace (Appendix~\ref{app:results}). A
single engine hosts both
drafters over one target: the suffix drafter has no parameters and the head adds
${\sim}1.4$\,GB.

\paragraph{Why not run both drafters and keep the winner?}
Because proposing is not free: each proposal costs a draft-head forward pass or a
suffix-tree lookup, every rejected token still consumes verification compute, and
running both drafters doubles the draft cost while throwing away the loser's
proposals---exactly the compute that becomes scarce under load. The measured
version, union drafting, buys no more acceptance than routing (43\% either way)
and lands at $1.36\times$ against the router's $1.70\times$ (Appendix~\ref{app:results}).

\paragraph{Training the learned components.}
The copy-rate probe is a linear read-out on the layer-normalized prompt-final
state, trained to regress each trace call's measured copy rate, with train and
test split by task. It reads a state the target already produces at decode step
zero, so routing costs one vector product. Off-the-shelf EAGLE-3 heads are trained
on generic chat data and fail here, and the failure tracks the deep-research
writing style rather than the language (Appendix~\ref{app:overheads}); we therefore train the head
on the agent's own trajectories, which are on-policy by construction.

\paragraph{Plan--Fanout--Patch: creating recycling by construction.}

The two mechanisms above exploit whatever recycling the workload already contains.
Its largest serial cost, however, is under our control: the writer is one long
call that decodes the whole report and dominates tail latency.
\emph{Plan--Fanout--Patch} (PFP) restructures it. A plan call produces an outline
and assigns each summary to exactly one section, and the sections then decode in
parallel. Each section call is prompted with the summaries its own section owns
plus that section's contract---not with all the summaries. That narrowing is the
point of the split: a section handed three sources transcribes and condenses those
three, so its copy rate lands on the steep part of $S_{\mathrm{suffix}}$, where a
whole-report writer must select and paraphrase across all summaries.
Because reuse is position-independent, each summary's cached KV is loaded by
whichever section owns it, so the fanout still prefills every summary exactly once.
What it changes is that one serial decode becomes $N$ parallel decodes, each more
copy-heavy than the call it replaces. Source ownership also makes cross-section
duplication structurally rare rather than something to repair afterwards. A single
reviewer pass then restores coherence by emitting
\emph{anchored insertions}: it names a position and the text to insert, and never
rewrites what exists, so the repair obeys the paper's own thesis. Not every report
should fan out, and the gate is the read-out itself: a writer call whose predicted
copy rate is low is about to transform its sources rather than transcribe them, so
PFP falls back to the sequential writer.

PFP is also the existence proof for the claim above: orchestration that
\emph{preserves} fidelity---every section still sees the sources it must
cite---is cheap, whereas compressing what an agent sees is not. It does alter
what the writer emits, so we price it outside the inference core. Patches recover
90\% of the coherence raw fanout loses, leaving $-0.2$ RACE (95\% CI $[-0.6,
0.2]$) against the sequential writer, widening the end-to-end cut over the
strongest prior stack by 14.4 points at concurrency one ($22.2\%\to36.6\%$) and
by 7.2 in the contended deployment regime ($18.6\%\to25.8\%$; Appendix~\ref{app:pfp}).

\section{Experiments}
\label{sec:experiments}

\paragraph{Setup.}
We serve Qwen3-32B on four NVIDIA RTX 6000 Ada 48\,GB GPUs (TP$=$4) and run the pipeline characterized above on the complete test sets of DeepResearchBench~\cite{du2025deepresearchbenchcomprehensivebenchmark}, DeepResearchGym~\cite{coelho2025deepresearchgymfreetransparentreproducible} and DeepSearchQA~\cite{gupta2026deepsearchqabridgingcomprehensivenessgap}---every task each defines, not a sample. These tasks are disjoint from the 800-task characterization trace: no task, query or retrieved document is shared, the trace coming from the benchmarks' development splits and an internal query pool, and the probe, head and threshold are fit on the trace only. Timings are averaged over three runs, with 95\% CIs from a task-level bootstrap ($10^4$ resamples). Each drafter proposes a fixed number of tokens per step (up to 24 for suffix, 3 for head); the tolerance is $\varepsilon{=}0.12$ in the ablations and preset by role in the deployed configuration. \emph{Baselines}: vLLM~\cite{vllm}; prefix caching; CacheBlend~\cite{cacheblend}; KVCOMM~\cite{kvcomm} and RelayCaching~\cite{relaycaching}, re-implemented here; EAGLE-3~\cite{eagle3}; SuffixDecoding~\cite{suffixdecoding}; and stacks combining reuse with each drafter, including our trajectory-trained head---the best stack buildable from prior components. All prefill-reuse baselines run at matched reuse coverage, with CacheBlend's budget raised until its quality matches ours, so the comparison is at equal quality rather than equal budget. \emph{Quality}: three LLM judges (Gemini, GPT-4.1-mini, Kimi-K2) and a 60-pair human study, with an equivalence margin of $\delta{=}3$ points pre-registered before running the system.

\begin{table*}[t]
\centering
\footnotesize
\setlength{\tabcolsep}{2pt}
\begin{tabular}{@{}l c cccc cc@{}}
\toprule
 & DRBench & \multicolumn{4}{c}{DRGym} & \multicolumn{2}{c}{DSQA} \\
\cmidrule(lr){2-2}\cmidrule(lr){3-6}\cmidrule(lr){7-8}
 & RACE & Clar. & Ins. & KPR & CR & F1 & AC \\
\midrule
Baseline & 37.2 & 42.9 & 60.6 & 56.6 & 99.1 & 39.0 & 28.0 \\
Ours (core) & 37.0 & 42.6 & 60.3 & 56.0 & 98.6 & 38.7 & 27.7 \\
\midrule
$\Delta$ & $-0.2$ & $-0.3$ & $-0.3$ & $-0.6$ & $-0.5$ & $-0.3$ & $-0.3$ \\
95\% CI & $[-.9,.5]$ & $[-1.1,.5]$ & $[-1.2,.6]$ & $[-1.8,.6]$ & $[-1.4,.4]$ & $[-1.8,1.2]$ & $[-1.9,1.3]$ \\
\bottomrule
\end{tabular}
\caption{\textbf{Report quality with the inference core}, paired per task on each benchmark's native metrics. DRBench/DRGym/DSQA: DeepResearchBench/DeepResearchGym/DeepSearchQA; RACE: overall report score (0--100); Clar./Ins.: judge-scored clarity/insightfulness (0--100); KPR: key-point recall; CR: citation recall; F1: answer F1; AC: tasks with all answers correct (all \%).}
\label{tab:quality}
\end{table*}

\subsection{End-to-End Performance}
\label{sec:e2e}

Table~\ref{tab:main} reports the baseline ladder in the two extreme serving regimes. We compare against the strongest prior stack \emph{in each regime}, which is not the same system throughout. At concurrency one it is CacheBlend with our trajectory-trained head ($1.41\times$). Once verification turns compute-bound, a draft head pays a forward pass on every step while a suffix drafter pays none, so at 16-way CacheBlend + SuffixDecoding overtakes it ($1.23\times$). That switch is itself evidence for the design: under load the best fixed configuration converges on the parameter-free drafter our router already selects for the transcriptive 55\% of calls. The core cuts \textbf{22.2\%} over that stack at concurrency one and \textbf{18.6\%} in the deployment regime (live search, 16 concurrent tasks). Over vanilla vLLM the cuts are 45.0\% and 33.7\% ($1.82\times$ and $1.51\times$), with writer TTFT down 74.4\%. The margin widens with load: a fixed suffix drafter also runs on the rewrite-heavy 45\% of calls, whose mostly-rejected proposals consume verification compute that is nearly free on an idle machine and contended on a busy one. The two omitted regimes bracket these margins rather than interpolate them: cached 16-way is the most favorable (23.8\%), live single-task the least (17.0\%). For the core, p95 tracks p50 within 4\% (Appendix~\ref{app:results}).

\begin{table}[t]
\centering
\footnotesize
\setlength{\tabcolsep}{4pt}
\begin{tabular}{@{}lrrr@{}}
\toprule
 & \multicolumn{2}{c}{cached, 1 task} & live, 16 tasks \\
\cmidrule(lr){2-3}\cmidrule(lr){4-4}
System & E2E & TTFT & E2E \\
\midrule
vLLM & $1.00\times$ & $1.00\times$ & $1.00\times$ \\
\;+ prefix caching & $1.02\times$ & $1.12\times$ & $1.02\times$ \\
\;+ CacheBlend & $1.14\times$ & $2.20\times$ & $1.11\times$ \\
\;+ SuffixDecoding & $1.22\times$ & $1.00\times$ & $1.10\times$ \\
\;+ CacheBlend + spec.\ head & $1.41\times$ & $2.20\times$ & $1.13\times$ \\
\;+ CacheBlend + Suffix & $1.39\times$ & $2.20\times$ & $1.23\times$ \\
\midrule
Ours (core) & $\mathbf{1.82\times}$ & $\mathbf{3.90\times}$ & $\mathbf{1.51\times}$ \\
\midrule
\emph{vs.\ vLLM} & 45.0\% & & 33.7\% \\
\emph{vs.\ strongest here} & 22.2\% & & 18.6\% \\
\bottomrule
\end{tabular}
\caption{\textbf{End-to-end speedup, p50.} The strongest prior stack differs by regime: CacheBlend + our trajectory-trained head at concurrency one, CacheBlend + SuffixDecoding at 16-way. KVCOMM and RelayCaching, the closest agent-side reuse baselines, reach $1.12\times$/$1.10\times$ at concurrency one (Appendix~\ref{app:results}). Rows are means over three runs; task-level bootstrap CIs $\pm.03$ or less.}
\label{tab:main}
\end{table}

The gain composes as the stage model predicts: prefill falls from 25\% of vLLM's end-to-end time to 9.0\% and decode from 70\% to 41.2\%---44.8 points against 45.0 measured---and the saving concentrates in the reuse-heavy roles (Appendix~\ref{app:results}). On a second target---Qwen3-8B, probe and head re-fit, nothing else changed---the margins are 20.7\% at concurrency one and 22.2\% at 16-way (Appendix~\ref{app:results}).

\subsection{Report Quality}
\label{sec:quality}

The core leaves decode outputs untouched---speculation is lossless---and perturbs prefill only within the $\varepsilon$ residual budget, so any quality effect can come only from blending. Table~\ref{tab:quality} reports paired quality with and without the core on each benchmark's native metrics. We lead with the four objective metrics---citation recall, key-point recall, F1, all-correct rate---which do not depend on a judge's reading. Each moves by at most 0.6 points, with an interval containing zero, and the judge-scored metrics agree ($-0.2$ RACE). TOST with the pre-registered $\delta{=}3$ rejects $|\Delta|>\delta$ in both directions on every metric (all one-sided $p<0.05$). The margin is calibrated: injected blending-style errors cost the judges $\approx0.45$ points each, so $\delta{=}3$ is worth about seven of them and the observed $-0.2$ under half of one. The differences are sign-consistent (all seven negative, one-sided sign test $p=0.008$). The core therefore carries a small, systematic cost; our claim is that it is bounded below practical significance, not that it is zero. A post-hoc tightening to $\delta{=}1.5$ leaves RACE, clarity, insightfulness and citation recall equivalent, while key-point recall, F1 and all-correct become inconclusive. The human study is consistent with that bound rather than proving equivalence (92 of 180 blinded judgments, 51.1\%, 95\% CI $[43.0,59.2]$ clustered by pair, inter-rater Krippendorff $\alpha=0.71$, powered to detect preferences beyond $\pm12$ points).

Means can hide a tail. With every task re-scored by the RACE judge as a common yardstick, the per-task paired difference has 5th percentile $-1.8$ and 1st percentile $-2.6$, against a baseline test--retest 1st percentile of $-3.0$. The sharper risk is decision flips. At the fixed $\varepsilon{=}0.12$ budget (conservative: the deployed role-preset budget lowers flips to 1.0\%, \S Ablations), our blending changes 2.4\% of supervisor decisions relative to full recomputation; 4.2\% of tasks contain a flip, averaging $-2.1$ RACE, the three worst at $-4.1$, $-3.6$ and $-3.4$---outside the re-scoring band. This residual risk is why the criterion is chosen to minimize flips rather than mean quality; no flipped task, however, produces a report the judges score as failing.

\subsection{Ablations}
\label{sec:ablations}

Table~\ref{tab:ablation} varies one mechanism at a time. On the prefill side the quota criteria recompute a fixed 15\% per call; the $\varepsilon$-budget row fixes $\varepsilon{=}0.12$, matching that 15\% on trace average, but writer calls---their reused content cleaner than average---realize ${\sim}10\%$, which, with the 2.6\% gate pass, explains the lower writer TTFT. Report-level scores compress blending damage---every variant sits inside the judge-noise band---so we also report the metric the mechanism actually touches: the flip rate against full recomputation. The product criterion more than halves the flip rate of either single signal. Deviation-only must recompute 34\% of tokens, $2.3\times$ our budget, to match our quality, at 78\% higher TTFT (Appendix~\ref{app:results}). The $\varepsilon$ budget is a surrogate, not a bound, so we measure where it fails: the realized relative error has median 0.07 and p99 0.21, exceeding the tolerance on 9\% of calls---calls that hold 71\% of all flipped decisions. The deployed system therefore presets a tighter $\varepsilon$ for supervisor calls, whose decisions these flips are (Appendix~\ref{app:overheads}), lowering the flip rate to 1.0\% for 0.4 points of latency.

On the decode side, routing by predicted copy rate beats every fixed drafter and every alternative that avoids prediction. Replaying the trace fits the two speedup laws whose crossing defines the threshold; realized per-call speedups collapse onto them (Appendix~\ref{app:results}). The most demanding alternative needs no training, calibration or probe: emit eight tokens with a default drafter, measure their prompt overlap, and route on that. It is the strongest non-predictive route at $1.41\times$, still $0.29$ behind: warm-up tokens run unspeculated, and copying interleaves with rewriting, so a call's opening tokens are a biased sample of what it will copy. In end-to-end terms the prediction is worth 8.4 points against that route and 10.7 against the best table-driven one. An oracle given the true copy rate reaches $1.76\times$, so routing captures 92\% of what the signal can offer; an oracle that picks the faster drafter with hindsight reaches only $1.79\times$, so copy rate loses almost nothing as a proxy for which drafter fits (Appendix~\ref{app:results}).

\begin{table}[t]
\centering
\footnotesize
\setlength{\tabcolsep}{4pt}
\begin{tabular}{@{}lrrr@{}}
\toprule
\emph{Prefill} (15\% recompute) & Qual. & Flip\% & TTFT \\
\midrule
random & 35.4 & 14.2 & 0.95 \\
deviation-only~\cite{cacheblend} & 36.2 & 8.1 & 0.92 \\
attention-only~\cite{qcfuse} & 36.0 & 9.7 & 0.93 \\
product, $\varepsilon$-budget (ours) & \textbf{37.0} & \textbf{2.4} & \textbf{0.80} \\
full recompute (upper bound) & 37.2 & 0.0 & 3.11 \\
\midrule
\emph{Decode} (per call) & \multicolumn{2}{r}{Speedup} & Acc.\% \\
\midrule
no speculation & \multicolumn{2}{r}{$1.00\times$} & --- \\
suffix only~\cite{suffixdecoding} & \multicolumn{2}{r}{$1.30\times$} & 38 \\
specialized head only & \multicolumn{2}{r}{$1.33\times$} & 38 \\
role $\times$ template lookup & \multicolumn{2}{r}{$1.35\times$} & 39 \\
observe 8 tokens, then route & \multicolumn{2}{r}{$1.41\times$} & 41 \\
routed by $\hat c$ (ours) & \multicolumn{2}{r}{$\mathbf{1.70\times}$} & 43 \\
oracle (true $c$) & \multicolumn{2}{r}{$1.76\times$} & 45 \\
\bottomrule
\end{tabular}
\caption{\textbf{Ablations.} Prefill: quality on RACE, flip rate against full recomputation, writer TTFT in seconds; quota rows recompute 15\% per call, ours fixes $\varepsilon{=}0.12$ (15\% trace-average): flip rates compare at matched average budget; TTFT reflects what each criterion spends on writer calls. Decode: aggregate speedup on a trace replay (total baseline over total drafted decode time), $\pm.02$ bootstrapped over calls. Rows omitted for space (generic EAGLE-3, SpecDec++, and four more) are in Appendix~\ref{app:results}; none reaches the routed system.}
\label{tab:ablation}
\end{table}

\paragraph{Overheads.}
The probe adds one vector product per call (8.3\,$\mu$s); the head adds 1.4\,GB (memory-pressure fallback: suffix-only routing); the gate pass adds at most 2.6\% to prefill. Calibration is three one-time artifacts ($\sim$1 GPU-hour of trace replay plus 8 of head training); it survives template rewrites (Appendix~\ref{app:overheads}) and repays in roughly 1{,}500 tasks against the strongest prior stack; one-off deployments should use fixed suffix-only speculation with attention-guided reuse.

\paragraph{Limitations.}
Our evaluation covers two pipeline families, two model families, and one accelerator. The second pipeline and the second model family (GPT-Researcher, Llama-3.1-8B) are evaluated end to end in Appendix~\ref{app:results}. The LLM share is hardware-relative---an H100-class replay puts it at 64\% rather than 78\%, projecting our margin at roughly 15.8\% rather than 18.6\% (Appendix~\ref{app:results}). We evaluate up to 16-way concurrency and do not know where the curves cross beyond it. The $\varepsilon$ budget is a first-order surrogate, not a bound: exceeded on 9\% of calls; quality is equivalent in aggregate within our pre-registered margin, but the three worst tasks fall outside the re-scoring band. The routing threshold must be re-calibrated per deployment, above all across hardware; skipping it costs only 0.03 of the $1.55\times$ routed decode speedup at 16-way. We did not implement the alternative our framing invites---serving-layer span splicing---because the target emits a well-formed reference on only 63\% of transcriptive calls (Appendix~\ref{app:overheads}).

\section{Conclusion}
\label{sec:conclusion}

Deep research agents spend their time serving content they already
produced---the price of faithful natural-language exchange between agents,
not an implementation defect. Per-call copy rates are bimodal, and---our
central finding---linearly decodable from the target's prompt-final hidden
state before a call emits a token, even with the template held fixed. One read
settles the drafter and repair runs under a role-preset error budget,
together cutting end-to-end latency by 17.0--23.8\% over the strongest prior
stack in each regime and 33.7--45.0\% over vanilla vLLM, with report quality
statistically equivalent within a pre-registered margin. Agentic pipelines are not streams of independent
requests---they re-serve their own intermediate products, and the serving
layer can know how, per call, before generation begins.

\bibliography{main}

\clearpage
\setcounter{secnumdepth}{1}
\setcounter{table}{0}
\setcounter{figure}{0}
\setcounter{algorithm}{0}
\renewcommand{\thetable}{A\arabic{table}}
\renewcommand{\thefigure}{A\arabic{figure}}
\renewcommand{\thealgorithm}{A\arabic{algorithm}}
\appendix
\raggedbottom

\section{Positioning and Topology Survey}
\label{app:positioning}

Table~\ref{tab:timing} places each prior line's deciding signal in time. Our prefill signal is not earlier than CacheBlend's---KV deviation is also computed inside the prefill---but one \emph{pre-call} prediction additionally settles the drafter, which no in-call signal can do.

Table~\ref{tab:survey} reports the topology survey of the main paper's characterization section. Named rows are systems whose code we read; grouped rows report counts for systems assessed from documentation and observed request patterns. Of the two exceptions, one streams sources straight to the writer with no coordinator round-trip, removing supervisor-side reuse but not writer-side reuse; the other condenses each researcher's findings before they reach either stage, so its coordinator re-ingests only digests and its writer never sees the full summaries, removing both reuse sites.

\section{Robustness of the Characterization}
\label{app:charrobust}

\paragraph{The split is not a role artifact.}
Conditioning on role leaves every within-role distribution bimodal (writer $D{=}0.041$, researcher $D{=}0.026$, supervisor $D{=}0.031$, all $p<10^{-3}$); role explains only $\eta^2{=}0.31$ of copy-rate variance, and assigning each role its majority mode would still misassign 18\% of all calls relative to the routing threshold.

\paragraph{It is not an artifact of pooling dependent calls.}
The 15{,}296 calls are nested in 800 tasks, so the dip test's independence assumption fails on the pooled sample; repeating it on per-task \emph{mean} copy rates also rejects unimodality ($D{=}0.029$, $p<10^{-3}$).

\paragraph{It is not an artifact of the span parameter.}
Sweeping the minimum matched-span length $L\in\{1,2,4,8,16\}$: at $L{=}1$ vocabulary overlap inflates $c$ and blurs the modes, but from $L{\ge}4$ the dip statistic ($0.038/0.036/0.033$ at $L{=}4/8/16$), the mode locations, the probe's $R^2$ ($0.71/0.70/0.68$) and the threshold are stable. A shuffled-pair control puts chance overlap at $0.31$ for $L{=}1$ but only $0.06$ for $L{=}4$, below either mode. We use $L{=}4$.

\paragraph{It reproduces across models and frameworks.}
Table~\ref{tab:crossmodel} repeats the characterization on a second Qwen size and a non-Qwen family, and on an independent framework (GPT-Researcher, 100 tasks: dip $D{=}0.033$, modes $0.21/0.77$). The probe re-fits cheaply per model, while zero-shot transfer degrades---as it should if it reads model-internal state.

\begin{table*}[t]
\centering
\footnotesize
\setlength{\tabcolsep}{6pt}
\begin{tabular}{@{}llll@{}}
\toprule
Method & Signal & Decided & Controls \\
\midrule
CacheBlend & KV deviation & in-prefill & prefill \\
SpecDec++ / Bandit & accepted drafts & in-decode & decode \\
Skeleton/STORM & --- & offline & structure \\
\textbf{Ours} & \textbf{predicted copy rate} $+$ \textbf{attention$\times$deviation} & \textbf{pre-call} $+$ \textbf{in-prefill} & \textbf{both} \\
\bottomrule
\end{tabular}
\caption{Where each line's deciding signal comes from.}
\label{tab:timing}
\end{table*}

\begin{table}[t]
\centering
\footnotesize
\setlength{\tabcolsep}{4pt}
\begin{tabular}{@{}lcc@{}}
\toprule
Framework / product & re-ingests & writer sees all \\
\midrule
\texttt{open\_deep\_research} & yes & yes \\
GPT-Researcher & yes & yes \\
STORM & yes & yes \\
Four further OSS frameworks & 3/4 & 4/4 \\
Two hosted products & 1/2 & 1/2 \\
\midrule
total & 7/9 & 8/9 \\
\bottomrule
\end{tabular}
\caption{Topology survey (nine systems).}
\label{tab:survey}
\end{table}

\begin{table}[t]
\centering
\footnotesize
\setlength{\tabcolsep}{4pt}
\begin{tabular}{@{}lcccc@{}}
\toprule
Target & dip $D$ ($p$) & probe $R^2$ & 0-shot $R^2$ & spd. \\
\midrule
Qwen3-32B & .038 ($<10^{-4}$) & 0.71 & --- & $1.70\times$ \\
Qwen3-8B & .035 ($<10^{-4}$) & 0.66 & 0.61 & $1.63\times$ \\
Llama-3.1-8B & .031 ($<10^{-3}$) & 0.64 & 0.42 & $1.58\times$ \\
\bottomrule
\end{tabular}
\caption{Cross-model external validity. spd.: decode speedup of copy-rate-routed speculation on that target.}
\label{tab:crossmodel}
\end{table}

\section{Probe Controls}
\label{app:probe}

\paragraph{The signal is present at step zero.}
Reading the state after several generated tokens does not meaningfully improve the probe ($R^2{=}0.71$ at $t{=}0$ against $0.74$ at $t{=}16$, overlapping intervals), so the prediction is genuinely available before generation.

\paragraph{It is not a re-derivation of surface cues.}
Against a surface-feature baseline (role one-hot and prompt-length features) the probe gains $0.24$ in $R^2$. A stronger prompt-only baseline---a frozen sentence encoder regressed on the full prompt text---reaches only $R^2{=}0.52$, and collapses to $0.18$ in the instruction-fixed setting where the probe still retains $0.41$ (the surface baseline retains $0.22$).

\paragraph{The accuracy the decision needs.}
In levels the probe's mean absolute error is $0.12$ (p90 $0.24$), so it does not recover $c$ exactly. The router needs less than that. Quantizing $\hat c$ into five 20-point buckets and routing on the bucket reaches $1.69\times$ against $1.70\times$ for the raw value, and ten buckets are indistinguishable from raw. Of the 9\% of calls the probe places on the wrong side of $c^{*}$, three quarters have a true copy rate within $0.20$ of $c^{*}$, where a misroute costs a median 25\% of that call's decode time; the remaining 2.2\% of all calls sit far from the threshold and carry almost half of the gap to the $1.76\times$ oracle.

\paragraph{It is not a corollary of future-token decodability.}
Decoding the first $k$ tokens from the same state ($k{=}8/16/32$) and using their overlap with the prompt as a copy-rate estimate---the Future Lens route---reaches $R^2{=}0.38$ at best and routes at $1.38\times$, against the probe's $0.71$ and $1.70\times$. It is also worse than paying for eight real tokens and measuring their overlap directly ($1.41\times$, Table~3 of the main paper), which is the practical version of the same idea.

\paragraph{It follows meaning rather than form.}
Across 120 held-out calls and three perturbation families (instruction rewriting, e.g.\ ``compose''$\to$``critique''; summary shuffling; irrelevant-filler injection) the prediction moves in the semantically expected direction in 86\% of cases. The probe reads one layer (24 of 64), chosen on validation data. The \emph{gate} layer used by attention-guided recomputation is a separate choice: report quality varies by ${\le}0.3$ RACE points across gate layers 16--40, and collapses only when the gate sits in the first four layers.

\paragraph{Copy rate is one of a family.}
Reading the same state with the same linear form recovers two further relations between the upcoming output and its input---how much of the output will be supported by the prompt rather than parametric memory ($R^2{=}0.63$) and how much it will compress the spans it draws on ($R^2{=}0.58$)---and one binary property, whether the output will preserve source order (AUC $0.81$).

\section{Full Results}
\label{app:results}

\paragraph{All four serving regimes.}
Table~\ref{tab:regimes} gives the two intermediate regimes omitted from the main paper. Cuts over vLLM shrink as retrieval and load take larger shares; the core's margin over the best baseline in each regime widens with concurrency.

\begin{table}[t]
\centering
\footnotesize
\setlength{\tabcolsep}{4pt}
\begin{tabular}{@{}lrrr@{}}
\toprule
Regime (LLM share) & vs.\ vLLM & vs.\ strongest & PFP adds \\
\midrule
cached, 1 task (95\%)$^{*}$ & 45.0 & 22.2 & $+14.4$ \\
live search, 1 task (78\%) & 36.9 & 17.0 & $+11.0$ \\
cached, 16 tasks (95\%) & 41.0 & 23.8 & $+9.2$ \\
live search, 16 tasks (78\%) & 33.7 & 18.6 & $+7.2$ \\
\bottomrule
\end{tabular}
\caption{End-to-end latency reduction (\%) of the core across regimes, and the extra points PFP adds to the vs.-strongest margin. ``Strongest'' is the best prior stack in that regime. $^{*}$LLM shares are re-measured on the evaluation workload and rounded (95\% cached, 78\% live); the 92/4/4 split quoted in the main paper is the 800-task trace decomposition.}
\label{tab:regimes}
\end{table}

\paragraph{Concurrency sweep.}
Table~\ref{tab:concurrency} scans open-loop concurrency under cached retrieval. The ``strongest'' column tracks the best prior stack at each concurrency, which is not one system throughout: CacheBlend + specialized head leads at concurrency one, but from four-way on CacheBlend + SuffixDecoding overtakes it, since a draft head pays a forward pass per step and a suffix drafter pays none. p95 tracks p50 within 4\% for the core at every point (the PFP row gains slightly more at the tail, 5.4\%); driven to saturation the full system sustains $1.58\times$ vLLM's task rate, so latency is not bought with goodput.

\begin{table}[t]
\centering
\footnotesize
\setlength{\tabcolsep}{4pt}
\begin{tabular}{@{}lrrr@{}}
\toprule
Conc.\ tasks & strongest & core & core margin \\
\midrule
1 & 29.3 & 45.0 & 22.2 \\
4 & 25.4 & 42.3 & 22.7 \\
8 & 24.0 & 41.6 & 23.2 \\
16 & 22.6 & 41.0 & 23.8 \\
\bottomrule
\end{tabular}
\caption{Latency reduction vs.\ vLLM (\%) and the core's margin over the best prior stack at each concurrency.}
\label{tab:concurrency}
\end{table}

\paragraph{Stage decomposition.}
Table~\ref{tab:stagedecomp} decomposes every ladder row into remaining stage time as a share of vLLM's end-to-end time, so each published speedup is re-derivable: each row's E2E is the reciprocal of its total. Prefill entries are aggregate, not per-call---for the reuse systems they come from the role decomposition below---and the decode column is $70/s$ for that row's decode speedup.

\begin{table*}[t]
\centering
\footnotesize
\setlength{\tabcolsep}{5pt}
\renewcommand{\arraystretch}{0.88}
\begin{tabular}{@{}lrrrrrr@{}}
\toprule
System & prefill & decode & other & total & E2E (p50) & E2E (p95) \\
\midrule
vLLM & 25.0 & 70.0 & 5.0 & 100.0 & $1.00\times$ & $1.00\times$ \\
\;+ prefix caching & 23.1 & 70.0 & 5.0 & 98.1 & $1.02\times$ & $1.01\times$ \\
\;+ CacheBlend & 13.1 & 70.0 & 5.0 & 88.1 & $1.14\times$ & $1.12\times$ \\
\;+ KVCOMM & 14.5 & 70.0 & 5.0 & 89.5 & $1.12\times$ & $1.10\times$ \\
\;+ RelayCaching & 16.0 & 70.0 & 5.0 & 91.0 & $1.10\times$ & $1.08\times$ \\
\;+ EAGLE-3 & 25.0 & 64.8 & 5.0 & 94.8 & $1.05\times$ & $1.04\times$ \\
\;+ SuffixDecoding & 25.0 & 52.2 & 5.0 & 82.2 & $1.22\times$ & $1.25\times$ \\
\;+ CacheBlend + EAGLE-3 & 13.1 & 64.8 & 5.0 & 82.9 & $1.21\times$ & $1.19\times$ \\
\;+ CacheBlend + SuffixDecoding & 13.1 & 53.8 & 5.0 & 71.9 & $1.39\times$ & $1.41\times$ \\
\;\;\;\;\emph{w/ specialized head} & 13.1 & 52.6 & 5.0 & 70.7 & $1.41\times$ & $1.39\times$ \\
Ours (core) & 9.0 & 41.2 & 4.8 & 55.0 & $1.82\times$ & $1.89\times$ \\
Ours (core + PFP) & 9.0 & 30.8 & 5.0 & 44.8 & $2.23\times$ & $2.35\times$ \\
\bottomrule
\end{tabular}
\caption{Stage decomposition, in \% of vLLM end-to-end time, cached retrieval at concurrency one. Stage shares of the vanilla system are prefill 25\%, decode 70\%, retrieval + orchestration 5\%, re-measured on the evaluation workload; they differ slightly from the 800-task trace decomposition (92/4/4) because that one is measured over the trace. Orchestration dips under the core (shorter calls, less coordination waiting) and returns to baseline under PFP, which adds a plan call, a patch call and a fan-in.}
\label{tab:stagedecomp}
\end{table*}

\paragraph{Prefill saving by role.}
Table~\ref{tab:prefill-roles} shows why the aggregate prefill speedup ($2.8\times$) sits below the writer's own ($3.9\times$): the writer is one call, while the roles that reuse less carry more of the token mass.

\begin{table}[t]
\centering
\footnotesize
\setlength{\tabcolsep}{4pt}
\begin{tabular}{@{}lrrr@{}}
\toprule
Role (calls/task) & vLLM & CacheBlend & ours \\
\midrule
researchers (9) & 4.0 & 3.8 & 3.2 \\
supervisor reflections (3) & 12.0 & 5.2 & 3.5 \\
writer (1) & 9.0 & 4.1 & 2.3 \\
\midrule
all prefill & 25.0 & 13.1 & 9.0 \\
aggregate speedup & $1.00\times$ & $1.91\times$ & $2.78\times$ \\
writer-call TTFT & $1.00\times$ & $2.20\times$ & $3.90\times$ \\
\bottomrule
\end{tabular}
\caption{Prefill time by role, in \% of vLLM end-to-end time. Call counts are the median per task at the depth we run on the evaluation workload; the 800-task trace averages more calls per task because it spans deeper configurations.}
\label{tab:prefill-roles}
\end{table}

\begin{figure}[t]
    \centering
    \includegraphics[width=0.95\linewidth]{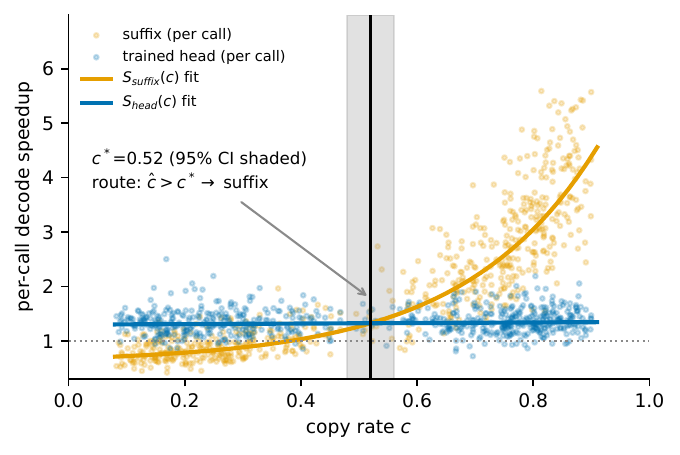}
    \caption{\textbf{Two speedup laws and the threshold.} Each drafter's realized per-call speedup as a function of copy rate; their crossing $c^{*}$ is the routing rule. The suffix law fits its calls with $R^2=0.81$, while the head law is nearly flat in $c$, so its own $R^2$ is close to zero by construction---these are the laws' fits, not the probe's $R^2$. $c^{*}=0.52$ (95\% CI $[0.48,0.56]$) is stable across targets ($0.55$) but shifts under load ($0.57$) and across hardware ($0.61$).}
    \label{fig:laws}
\end{figure}

\paragraph{The two speedup laws.}
Figure~\ref{fig:laws} shows each drafter's realized per-call speedup on the trace
replay against copy rate, with the two fitted laws whose crossing defines the
routing threshold.

\paragraph{Ablation rows omitted from the main paper.}
Prefill: the fixed top-15\% quota variant of our criterion reaches quality 36.8 at flip 3.9\% and TTFT 0.86\,s, and deviation-only needs 34\% of reused tokens---$2.3\times$ our budget---to match our quality, at 1.42\,s (78\% higher TTFT). Decode: generic EAGLE-3 reaches $1.08\times$ at 12\% acceptance, SpecDec++ $1.32\times$/39\%, try-then-switch $1.34\times$/39\%, union drafting $1.36\times$/43\%, and an oracle picking the faster drafter per call with hindsight $1.79\times$/46\%. The observe-then-route path additionally pays its eight warm-up tokens at unspeculated speed---negligible for the writer, but 6\% of the output on short supervisor reflections. The two strongest of these fail for structural reasons worth naming: union drafting buys no more acceptance than per-call routing (43\% either way) yet trails it by $0.34\times$, because acceptance is not speedup once every step verifies two drafts; and try-then-switch burns its trial window on the wrong half of a bimodal workload, so the misstart is systematic rather than occasional. Every fixed-drafter row is measured on the matched-coverage reuse stack, where a larger share of the prompt arrives as blended KV; blending perturbs the verification logits within the $\varepsilon$ residual, costing each fixed configuration a little acceptance (suffix 40\%$\to$38\%, union 45\%$\to$43\%). The router and oracle rows are measured on the same blended stack, so their acceptance figures (43\%, 46\%) already include this cost; we quote the fixed drafters' unblended numbers only to size the effect.

\paragraph{The deployment regime, remaining rows.}
Table~2 of the main paper gives the ladder at live search with 16 concurrent tasks for the systems that matter most; the rest of the ladder there is standalone EAGLE-3 $1.01\times$, RelayCaching $1.08\times$, KVCOMM $1.09\times$ and CacheBlend + EAGLE-3 $1.12\times$. None changes the identity of the strongest prior stack in that regime, which is CacheBlend + SuffixDecoding at $1.23\times$.

\paragraph{$|S|$ under the $\varepsilon$-budget.}
At matched average recomputation (15\%), the fixed quota spends 15\% on every call while the $\varepsilon$-budget adapts: the recomputed fraction has quartiles 4/9/19\% and a 95th percentile of 34\%. The upper tail is heavily perturbed reuse, where the quality gain concentrates.

\paragraph{Second target model.}
Repeating the ladder on Qwen3-8B---re-fitting the probe ($R^2{=}0.66$) and re-training the head, changing nothing else---over one benchmark's complete test set: at concurrency one the best prior stack reaches $1.38\times$ against our core's $1.74\times$ and full system's $2.11\times$ (margins 20.7\% and 34.6\%), and at 16-way $1.26\times$ against $1.62\times$ and $1.86\times$ (22.2\% and 32.3\%).

\paragraph{A second model family and workflow.}
We repeat the end-to-end evaluation of the full core on Llama-3.1-8B, using GPT-Researcher as another workflow. Table~\ref{tab:llama-gptr} reports the single-task end-to-end and TTFT speedups over vLLM, with one quality metric per benchmark.

\begin{table}[t]
\centering
\footnotesize
\setlength{\tabcolsep}{4pt}
\begin{tabular}{@{}lccccc@{}}
\toprule
 & & & DRBench & DSQA & DRGym \\
System & E2E & TTFT & RACE & F1 & Ins. \\
\midrule
vLLM & $1.00\times$ & $1.00\times$ & 39.8 & 40.6 & 62.4 \\
Ours (core) & $1.71\times$ & $3.73\times$ & 39.5 & 40.7 & 62.1 \\
\bottomrule
\end{tabular}
\caption{End-to-end generalization on Llama-3.1-8B with GPT-Researcher, one task at a time. E2E and TTFT are speedups over vLLM.}
\label{tab:llama-gptr}
\end{table}

\paragraph{Across an accelerator class.}
Replaying the trace's prompt and output length distributions on an H100-class node gives measured prefill and decode throughputs, from which the stage decomposition of Table~\ref{tab:stagedecomp} re-derives: the LLM share under live search falls from 78\% to 64\%, and within it the stage shares shift toward decode (prefill 21\%, decode 73\%). Using the concurrency-one threshold at 16-way instead of the re-fitted one costs 0.03 of the $1.55\times$ routed decode speedup in that regime---worth re-calibrating, but not a cliff. Re-fitting the two speedup laws on the H100-class node moves the threshold from $0.52$ to $0.61$---a larger shift than across targets ($0.52/0.55$) or across load ($0.57$), so hardware is the variable that most demands re-calibration. Composing these measured stage times with the same per-stage factors gives a projected cut over the best prior stack in the deployment regime of roughly 15.8\% rather than 18.6\%. This is a projection from measured stage times, not an end-to-end measurement.

\section{Plan--Fanout--Patch}
\label{app:pfp}

PFP is evaluated separately from the inference core because it alters what the writer emits. Sequential writing, fanout only, and fanout+patch trace a Pareto front: against the sequential writer's 37.0 RACE, raw fanout reaches 35.0 and fanout+patch 36.8, at 79\% and 82\% of the sequential writer's task latency respectively, so patches recover 90\% of the coherence drop for 3.4\% extra output tokens (contracts and patches). Cross-section duplication is 2.1\% with source ownership, against 11.8\% for fanout without it and 1.6\% for the sequential writer itself. On the objective metrics PFP moves citation recall by $-0.4$ and key-point recall by $-0.7$, both within their intervals. Its extra margin over the strongest prior stack falls from 14.4 points at concurrency one ($22.2\%\to36.6\%$) to 7.2 in the deployment regime ($18.6\%\to25.8\%$), because part of it is parallelism that only idle capacity pays for. What survives saturation is the half that reduces work: each section call sees only the sources it owns, so its copy rate lands on the steep part of $S_{\mathrm{suffix}}$ and each verification step accepts more tokens. Fanout itself neither adds nor removes prefill work, since each summary is blended and prefilled exactly once either way. The fanout gate is the step-0 read-out: a writer call whose predicted copy rate is low falls back to sequential writing, which agrees with a hand-built source-partition heuristic on 89\% of tasks.

\section{Overheads, Calibration and Design Alternatives}
\label{app:overheads}

\paragraph{Deployed configuration.}
For simplicity, the deployed system settles both repair questions by role, before inference: whether a call's reused KV is repaired at all, and the tolerance $\varepsilon$ of the calls that are---$0.08$ for supervisor calls, whose perturbations can alter subsequent agent decisions, and $0.12$ for ordinary writer calls. For calls assigned repair, prefill starts from the unrepaired reused KV. At the gate layer (layer 5 of Qwen3-32B), the reused tokens are recomputed and compared with their cached values, and tokens ranked by attention$\times$deviation, with scores summed across heads, are repaired until the estimated residual is at most $\varepsilon$ times its pre-repair value. The prompt-final state is then recomputed at layer 24 to predict the copy rate and select the drafter before decoding. The copy-rate probe does not set $\varepsilon$ or control repair, and reported probe accuracies use these post-repair states. All preliminary computation, gate work, repair and state recomputation are included in reported latency.

\paragraph{The selective-recomputation procedure.}
Algorithm~\ref{alg:kvreuse} states the attention-guided selective recomputation
of the main paper as pseudo-code.

\begin{algorithm}[t]
\caption{Attention-guided selective recomputation}
\label{alg:kvreuse}
\begin{algorithmic}[1]
\REQUIRE cached KV $\{\hat k_j,\hat v_j\}$ of the reused tokens; tolerance $\varepsilon$ preset by role (Deployed configuration above)
\STATE recompute the gate layer; score each token's deviation $\|\Delta v_j\|$
\STATE read the end-of-prompt query's attention $a_j$ at the gate layer
\STATE sort by $s_j = a_j\|\Delta v_j\|$; $S \leftarrow$ shortest prefix with $E(S)\le\varepsilon E(\emptyset)$
\STATE recompute the KV of $S$ at all layers; keep the rest cached, and continue prefill with the blended KV
\end{algorithmic}
\end{algorithm}

\paragraph{Robustness to prompt drift.}
Rewriting the writer and supervisor templates while freezing the probe, threshold and head retains $1.62\times$ of the $1.70\times$ routed speedup---89\% of the excess over no speculation---and re-fitting only the probe ($\sim$1 GPU-hour) restores $1.68\times$. The expensive artifact is the robust one: the head was trained on how this agent \emph{writes}, which a template edit does not change.

\paragraph{Amortization.}
At concurrency one the core saves 21.7 GPU-seconds per task over the strongest prior stack (62.3 over vanilla vLLM) on a 34.6\,s vanilla task; dividing the $\sim$9 GPU-hour calibration budget by the former gives the $\sim$1{,}500-task payback quoted in the main paper ($\sim$520 against vLLM). The trajectories the head trains on cost nothing extra: ordinary operation produces them anyway.

\paragraph{Where the error budget fails.}
Bucketing held-out calls by $E(\emptyset)$ quartile, the surrogate's rank correlation with the true output error degrades gracefully ($0.91/0.89/0.86/0.83$ from cleanest to dirtiest). In levels, the realized relative error under $\varepsilon{=}0.12$ has median $0.07$, p95 $0.15$ and p99 $0.21$, exceeding the tolerance on 9\% of calls. Those 9\% contain 71\% of all flipped decisions---a flip risk of 18.9\% against 0.8\% elsewhere---which is what makes the tighter supervisor preset worth deploying.

\paragraph{The ignored key drift.}
The first-order form holds the softmax weights fixed. A control isolates what that discards: reusing a prefix at shifted positions only (keys drift, values nearly unchanged) produces a true output error of $0.04\,E(\emptyset)$ on average, p95 $0.11$, p99 $0.19$---small even in its tail on this workload, which is what makes the approximation usable here.

\paragraph{The query-position proxy.}
$a_j$ is read at the end of the prompt while the damage accrues over the whole decode. Recomputing the selection with time-averaged decode attention---available offline---changes the selected set on 7\% of tokens and quality by 0.1 RACE points, and the flip rate is flat across output-length quartiles (2.6/2.4/2.3/2.5\%), so the single-position proxy hides no length-dependent failure.

\paragraph{Head specialization is domain shift, not an integration fault.}
The generic EAGLE-3 head accepts 12\% of drafted tokens here; the same code path on generic chat prompts accepts 68\%, in the range the head's authors report. Specializing on the agent's own trajectories raises acceptance to 38\%.

\paragraph{Why not stop decoding copied text altogether?}
Our framing invites a more radical answer: let the model emit a span reference and have the serving layer splice the text in. In transcriptive calls the longest single quotable span covers a median of 41\% of the output, and in only 12\% of such calls is the copied material concentrated in three or fewer spans, so copying is pervasive but interleaved. The binding constraint is control: asked to emit a span reference instead of the text, the target produces a well-formed, correctly-bounded reference on only 63\% of 200 transcriptive calls, silently reverting to generation on the rest. A splice scheme therefore needs a fallback path on roughly every third call plus engine support for reference expansion, whereas speculation captures the same redundancy losslessly.

\end{document}